\documentclass{article}
\usepackage{iclr2027_conference,times}
\usepackage{amsmath,amssymb,amsthm,booktabs,graphicx,array,tabularx,multirow,wrapfig,bm,subcaption}
\usepackage{hyperref,url}
\usepackage{bookmark}
\usepackage{xcolor,soul}
\definecolor{ruby}{rgb}{0.88, 0.07, 0.37}
\definecolor{tealblue}{rgb}{0.18, 0.40, 0.46}
\definecolor{rev_font}{rgb}{0.0, 0.0, 0.0}
\definecolor{rev_bg}{rgb}{1,1,0.62}
\newcommand{\tr}[1]{%
  \ifmmode
    {\color{rev_font}#1}%
  \else
    {\color{rev_font}#1}%
  \fi
}
\newcommand{\newtabcolor}{\color{rev_font}}

\hypersetup{
    hidelinks,
    bookmarks=true,         
    bookmarksopen=true      
}
\newtheorem{theorem}{Theorem}
\newtheorem{corollary}{Corollary}
\hypersetup{hidelinks}
\newcommand{\method}{\textsc{TopoAtom}}

\newtheorem{proposition}{Proposition}

\title{TopoAtom: Query-Conditioned Semantic Atomization for Zero-Shot Video Temporal Grounding}
\author{Zezhong Lv$^{1,2}$, Bing Su$^{3,4*}$, Jun Zhang$^{5,6,7}$, Guangyue Niu$^{1,2}$, Jian Zhao$^{7,8*}$, Limei Song$^{1,2*}$ \\
$^{1}$Tianjin Key Laboratory of Intelligent Control of Electrical Equipment, Tiangong University \\
$^{2}$School of Control Science and Engineering, Tiangong University \\
$^{3}$Beijing Key Laboratory of Big Data Management and Analysis Methods, Renmin University of China \\
$^{4}$Gaoling School of Artificial Intelligence, Renmin University of China\\
$^{5}$Institute of Information Engineering, Chinese Academy of Sciences \\
$^{6}$School of Cyberspace Security, University of Chinese Academy of Sciences \\
$^{7}$Institute of Artificial Intelligence (TeleAI), China Telecom \\
$^{8}$School of Artificial Intelligence, Optics and Electronics (iOPEN), Northwestern Polytechnical University \\
$^{*}$Corresponding to: subingats@gmail.com, zhaojian90@u.nus.edu, songlimei@tiangong.edu.cn
}
\iclrfinalcopy
\begin{document}
\maketitle

\begin{abstract}
Zero-shot video temporal grounding (ZS-VTG) increasingly leverages frozen multimodal models to localize natural-language queries without task-specific training.
Yet existing approaches largely build localization upon predefined temporal primitives, such as uniformly sampled frames or fixed-length clips, and subsequently measure their relevance to the query.
Such fixed granularity overlooks a fundamental property of videos: semantics are structurally organized rather than uniformly distributed along the timeline.
We introduce \textbf{\method{}}, a training-free framework that replaces predefined temporal primitives with adaptively discovered, query-conditioned semantic atoms.
Based on pairwise clip distances, we build an $H_0$-inspired connectivity filtration, whose component-merging process is compactly represented by a minimum spanning tree and its induced single-linkage hierarchy.
Starting from the whole video, \method{} traverses this hierarchy top-down and recursively splits a component only when a finer descendant exhibits stronger query correspondence; otherwise, the component is retained as a semantic atom.
These adaptive semantic atoms provide a structure-aware foundation for candidate generation.
We further calibrate each candidate using a topology-derived persistence score, moving beyond sole reliance on query relevance by explicitly incorporating inherent connectivity and compactness.
Experiments on Charades-STA, ActivityNet-Captions, and QVHighlights consistently demonstrate the effectiveness of \method{}.
\end{abstract}
%A coherent event may span multiple clips, while irrelevant content may itself form a semantically consistent region, making fixed temporal units an inadequate foundation for localization.
%Temporally disconnected components are evaluated over their contiguous runs and decomposed upon termination, yielding valid variable-length temporal units.

\section{Introduction}
\label{sec:intro}
\vspace{-0.3cm}
Video temporal grounding (VTG) aims to localize the temporal segment in an untrimmed video that best corresponds to a natural-language query.
Recent advances in large-scale vision--language models (VLMs) and multimodal large language models (MLLMs) have enabled a particularly appealing setting: zero-shot video grounding, where temporal localization is performed without task-specific training or temporal annotations.
Frozen vision--language representations enable localization through similarity estimation and proposal search \citep{frozen,TFVTG}, while other approaches exploit generated captions or reformulated queries to improve semantic alignment between video content and language descriptions \citep{MomentGPT,GranAlign,selfsims}.

\begin{figure}[t]
\vspace{0.0cm}
  \centering
  \setlength{\abovecaptionskip}{0.0cm}
  \setlength{\belowcaptionskip}{-0.0cm}
  \includegraphics[width=1\linewidth]{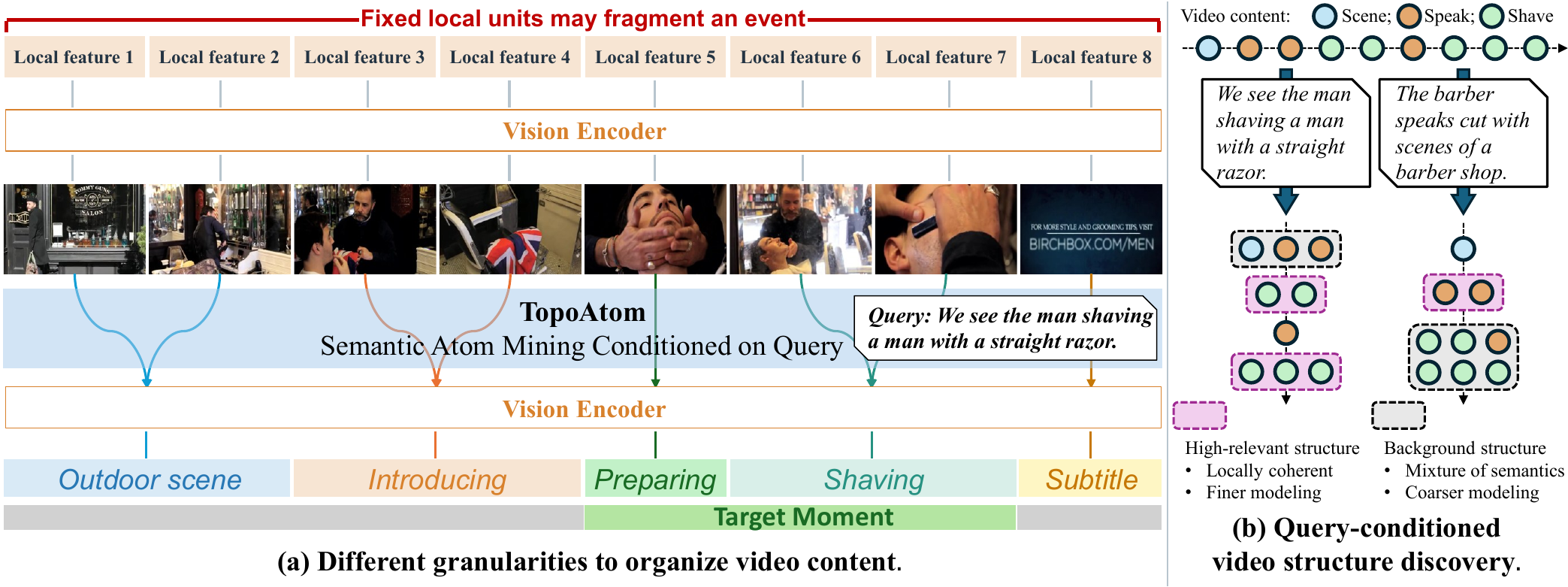}
  \caption{(a) Top: Existing zero-shot video grounding methods typically divide a video into uniform frames or clips and encode them independently, which can fragment temporally coherent semantics.
  Bottom: \method{} instead performs query-conditioned video structure discovery.
  (b) By adaptively grouping locally coherent content conditioned on the query, structures termed \emph{semantic atoms} are constructed to serve as base primitives for composing candidate moments.
  }
  \label{fig:motivation}
  \vspace{-0.6cm}
\end{figure}

Despite this progress, a fundamental issue in the visual representation underlying zero-shot grounding remains largely underexplored.
Most existing methods instantiate video evidence using uniformly sampled frames or fixed-length clips, which are independently encoded before subsequent similarity estimation, proposal construction, or multimodal reasoning.
Such a representation implicitly imposes a \emph{uniform temporal granularity} on the video.
However, video semantics are inherently non-uniform along the temporal axis: a coherent action may continuously span multiple neighboring clips, a transition may occur within a very short interval, and long portions of a video may contain rich yet query-irrelevant content.
Consequently, uniformly partitioning and independently encoding a video can fragment the coherent semantic event or introduce boundaries at locations unrelated to its semantic structure, as illustrated in the upper part of Figure~\ref{fig:motivation}(a).

Consider the example in Figure~\ref{fig:motivation}(a).
When the query asks for ``the man shaving a man with a straight razor,'' the video should be modeled with sufficient granularity around the preparation and shaving-related content, where subtle visual transitions are critical for identifying the target boundaries.
In contrast, clearly unrelated regions, such as an outdoor scene or a subtitle segment, provide little benefit from further fine-grained decomposition.
A different query could induce a substantially different ideal video partition.
Therefore, the query provides more than a matching signal used after visual encoding; it can serve as a prior for determining \emph{how the video itself should be organized}.

Motivated by this perspective, we propose \textbf{\method{}}, a training-free framework that discovers \emph{query-conditioned structures}, termed \emph{semantic atoms}, from the intrinsic temporal dynamics of a video.
% and uses them in place of uniformly predefined frames or clips for subsequent candidate construction and evaluation.
%Our central idea is to interpret the video as a structured collection of local semantic observations and exploit its connectivity evolution, inspired by $H_0$ persistent homology, to identify semantic units at adaptive temporal scales.
\method{} changes the basic localization primitive from a predefined temporal unit to the adaptive semantic atoms discovered jointly from video structure and query relevance, as illustrated in Figure~\ref{fig:motivation}(b).
The resulting structures preserve coherent temporal semantics, allocate fine-grained modeling capacity according to the query, and provide an explicit structural criterion for evaluating candidate moments.
Experiments on QVHighlights, Charades-STA, and ActivityNet-Captions demonstrate consistent improvements, validating the effectiveness of semantic atom discovery and topology-aware candidate evaluation.

Our main contributions are summarized as follows:
\begin{itemize}
    \item We propose \textbf{\method{}}, a training-free zero-shot video grounding framework that, to the best of our knowledge, is the first to introduce topology-inspired analysis into zero-shot VTG and model the intrinsic video structure in a query-conditioned manner.

    \item We develop a \textbf{query-conditioned semantic atom discovery} algorithm that constructs an $H_0$ merge hierarchy from clip-wise relations and performs query-adaptive top-down pruning to identify semantically coherent video units at adaptive temporal scales.

    \item We introduce \textbf{candidate persistence}, a topology-derived criterion that characterizes the interval between a candidate's internal connectivity and external attachment, providing complementary structural evidence for candidate evaluation.

    \item We conduct extensive experiments on multiple widely used benchmarks, demonstrating the effectiveness and general applicability of \method{} for zero-shot video grounding.
\end{itemize} 

\section{Related Work}
\label{sec:related}
\vspace{-0.3cm}
\textbf{Learning temporal localization.}
Supervised approaches learn from temporal annotations \citep{ctrl,qvhighlights,Univtg,bmdetr,msdetr}; while delivering precise localization, they suffer from high annotation costs and limited scalability.
Weak supervision mitigates this by using only video--sentence pairs, leveraging proposal competition \citep{rtbpn}, uncertainty-guided self-training \citep{huangws}, or global query context \citep{vgci}.
Our approach completely avoids model training, requiring no boundary or paired supervision.

\textbf{Grounding with frozen models.}
Frozen-model retrieval \citep{frozen} and TFVTG \citep{TFVTG} exploit pretrained similarities and temporal proposals. 
Moment-GPT \citep{MomentGPT} uses off-the-shelf multimodal language models, while GranAlign \citep{GranAlign} aligns rewritten queries and captions at different semantic granularities.
%Self-SiMS \citep{selfsims} addresses modality and language-style discrepancies using self-similarity for span generation.

Several recent methods attempt to refine the temporal modeling strategy.
For example, TAG \citep{TAG} introduces temporal pooling and temporal coherence clustering to aggregate semantically consistent video content, while T2SGrid \citep{TSGrid} reorganizes temporally ordered frames into spatial grids so that pretrained multimodal models can better capture local temporal dependencies.
Self-SiMS~\citep{selfsims} derives proposals from video self-similarity and subsequently uses query-aware reasoning. 
However, their visual modeling is still built upon video content sampled or grouped according to predefined temporal layouts.
The receptive field of the basic visual representation is therefore not determined by the intrinsic video organization or query semantics.
%Second, the construction of these visual units is largely independent of the grounding query.
%This is restrictive because the appropriate granularity for understanding a video is inherently query dependent.

\textbf{Topological Analysis and Persistent Homology.}
Topological data analysis (TDA), particularly persistent homology, provides a principled way to characterize multi-scale structures by tracking how topological features evolve over a filtration~\citep{chazal}.
Among different homology dimensions, $H_0$ persistence captures the evolution and merging of connected components, making it particularly suitable for modeling hierarchical connectivity in representation spaces.
Recent studies~\citep{TopologicalAutoencoders,ToMCLIP} have incorporated such topological priors into representation learning as training-time constraints.
%Topological Autoencoders~\citep{TopologicalAutoencoders,ToMCLIP} preserve multi-scale connectivity between the input and latent spaces through a differentiable topology-aware objective, demonstrating that persistent homology can serve as an effective structural regularizer for learned representations.
%More recently, Topological Alignment of Shared Vision-Language Embedding Space~\citep{ToMCLIP} applies persistent homology to vision--language models, introducing topology-preserving constraints to improve the global structural alignment of shared multimodal embedding spaces.
%Recent studies~\citep{TopologicalAutoencoders,ToMCLIP} primarily exploit topology as a training-time constraint on representation geometry.
In contrast, our work employs $H_0$ connectivity as a test-time structural analysis tool, using the induced merge hierarchy to discover adaptive semantic units and evaluate candidate moments for zero-shot video grounding.

\section{Method}
\label{sec:method}
\vspace{-0.3cm}
We introduce \method{}, a training-free framework that replaces uniformly predefined temporal units with query-conditioned semantic atoms for zero-shot video grounding.
%TopoAtom first uses short overlapping clips only as elementary observations to recover the latent semantic organization of the video.
%Once the semantic atoms are discovered, all subsequent candidate construction and evaluation are performed at the atom level.
%The overall pipeline consists of four key components: query-conditioned distance adjustment, $H_0$ merge hierarchy construction, query-adaptive top-down atom mining, and topology-aware candidate persistence.
\vspace{-0.2cm}
\subsection{Problem and local observations}\label{sec:problem}
\vspace{-0.2cm}
Given a video $V$ and query $Q$, video temporal grounding aims at predicting the segment that semantically matches the query. 
We sample $N$ overlapping base clips $X_i$ with window $L$ and stride $\Delta$, measured in sampled frames. 
A frozen VLM with visual encoder $\Phi_v(\cdot)$ and text encoder $\Phi_t(\cdot)$ is used to extract video and text embeddings 
\begin{equation}
 \mathbf v_i=\Phi_v(X_i),\qquad \mathbf q=\Phi_t(Q),\qquad
 \label{eq:similarity}
\end{equation}
and measure the cross-modal and segment-level relevance as cosine similarities $s(\cdot,\cdot)$ between the obtained features.
%\begin{equation}
% s(Y,Q)=\cos\bigl(\Phi_v(Y),\mathbf q\bigr), \qquad s(Y_a,Y_b)=\cos\bigl(\Phi_v(Y_a),\Phi_v(Y_b)\bigr).
% \label{eq:similarity}
%\end{equation}
%Here $Y$ may be a base clip or a longer continuous segment. 

Importantly, these uniformly sampled clips are used only as elementary observations for topology construction and semantic atom discovery.
They do not constitute the final localization primitives.
After atom mining, \method{} switches the basic unit of video analysis from fixed-length clips to a set of adaptive and temporally continuous semantic atoms.

\begin{figure}[t]
\vspace{0.0cm}
  \centering
  \setlength{\abovecaptionskip}{0.1cm}
  \setlength{\belowcaptionskip}{-0.0cm}
  \includegraphics[width=1\linewidth]{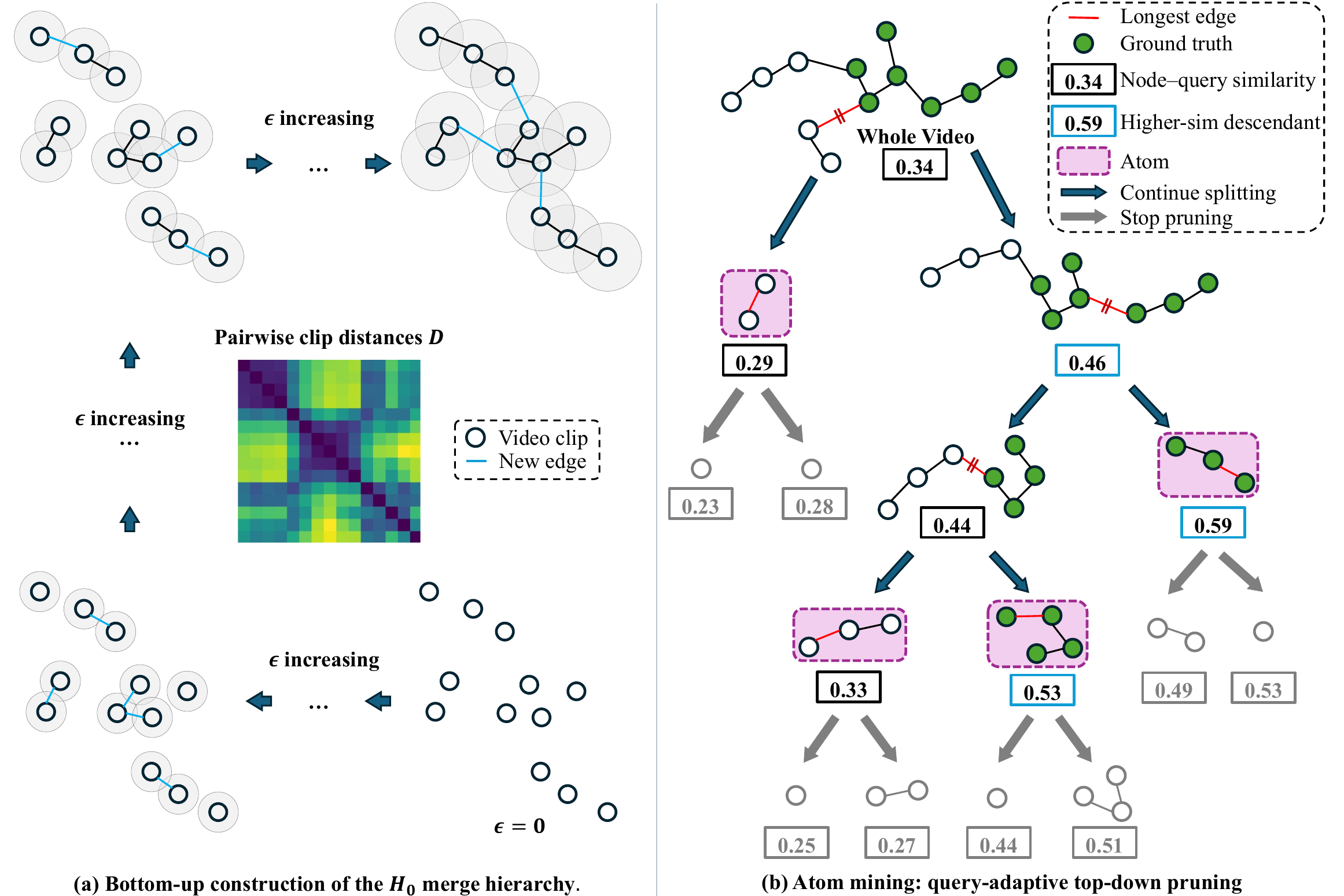}
  \caption{Atom discovery in \method{}.
(a) $H_0$ merge hierarchy construction. As the distance threshold $\epsilon$ increases, clips progressively merge into connected components, yielding an $H_0$ merge hierarchy from pairwise clip distances.
(b) Query-adaptive semantic atom mining. We traverse the hierarchy top-down and retain a node as a semantic atom when none of its descendants achieves higher query similarity; otherwise, the node is recursively split. The resulting query-conditioned atoms serve as adaptive primitives for subsequent candidate construction.
  }
  \label{fig:method}
  \vspace{-0.6cm}
\end{figure}

\subsection{Constructing video hierarchy}
\label{sec:h0_hierarchy}

The first stage of \method{} aims to recover the multi-scale semantic organization of the video.
%We begin from pairwise clip dissimilarities and then condition them on the query before constructing an $H_0$ connectivity hierarchy.

\textbf{\bm{$H_0$} connectivity filtration.}
For every pair of base clips $X_i$ and $X_j$ in the given video, we compute their visual dissimilarity as
\begin{equation}
    D_{ij}
    =
    1-s(\mathbf{v}_i,\mathbf{v}_j).
    \label{eq:base_distance}
\end{equation}
Based on $D$, we construct a weighted complete graph $G=(\mathcal{V},\mathcal{E})$, where each vertex corresponds to a base clip and the weight of edge $(i,j)$ is $D_{ij}$.
For a distance threshold $\epsilon$, we define the thresholded graph as
\begin{equation}
    G_{\epsilon} = (\mathcal{V},\mathcal{E}_{\epsilon}), \quad \mathcal{E}_{\epsilon} = \{(i,j)\mid D_{ij}\leq\epsilon\}
\end{equation}
At $\epsilon=0$, each clip forms an isolated connected component.
As $\epsilon$ gradually increases, new edges appear and previously separated components progressively merge.
Tracking this evolution yields the $H_0$ connectivity filtration of the video.

Since $H_0$ only depends on connected-component merges, the connected-component evolution of the filtration can be represented compactly by a minimum spanning tree $\mathcal{T} = \operatorname{MST}(G)$~\citep{carlsson2010,chazal}, as illustrated in Figure~\ref{fig:method}(a).
Following the edges of $\mathcal{T}$ in ascending order of their weights produces exactly the component-merging events required for $H_0$ persistence.
We organize these events into an $H_0$ merge hierarchy $\mathcal{H}$.

Each leaf node of $\mathcal{H}$ corresponds to one base clip.
Each internal node $u$ represents a connected component formed by merging its child components, and the root represents the entire video.
We denote the set of clip indices covered by node $u$ as $\mathcal{I}(u)$.
Therefore, $\mathcal{H}$ naturally provides a multi-scale structural decomposition of the video, ranging from individual clips to progressively larger semantic regions.

\subsection{Query-adaptive top-down semantic atom mining}
\label{sec:atom_mining}

The $H_0$ merge hierarchy captures the intrinsic connectivity structure of the video, but it does not by itself determine the appropriate semantic granularity for grounding.
We therefore introduce a query-adaptive top-down pruning procedure that selects a subset of hierarchy nodes as semantic atoms.

\textbf{Node--query similarity.}
For each hierarchy node $u$, the clips in $\mathcal{I}(u)$ may form either one temporally continuous interval or multiple disconnected temporal intervals.
We therefore decompose $\mathcal{I}(u)$ into its maximal temporally consecutive runs $\mathcal{R}(u)=\{R_1^u,R_2^u,\ldots,R_{K_u}^u\}$.
Let $X(R_k^u)$ denote the video segment covered by run $R_k^u$.
The similarity between query $q$ and node $u$ is then defined as
\begin{equation}
    S(u,q)
    =
    \frac{1}{K_u}
    \sum_{k=1}^{K_u}
    s\big(X(R_k^u),q\big),
    \label{eq:node_similarity}
\end{equation}
where $s(\cdot,\cdot)$ denotes the feature similarity.

Although Eq.~\eqref{eq:node_similarity} requires VLM evaluation for hierarchy nodes, it introduces little sequential overhead.
The complete merge hierarchy $\mathcal{H}$ is already determined before top-down pruning, and therefore all temporal segments
$\{X(R_k^u)\}$
required by every hierarchy node are known in advance.
Consequently, all node similarities can be obtained with only a small number of batched forward passes.
\tr{In fact, for a video with $T$ base clips, hierarchy scoring requires encoding at most $2T-1$ distinct video segments. 
This includes the $T$ base clips and at most $T-1$ additional contiguous segments.}
More detailed inference latency analysis is provided in Appendix~\ref{app:time}.

\textbf{Top-down pruning criterion.}
For a hierarchy node $u$, let $\operatorname{Desc}(u)$ denote the set of all strict descendants of $u$ in $\mathcal{H}$.
As presented in Figure~\ref{fig:method}(b), a node $u$ is retained as a semantic atom when $u$ is a leaf node, or none of its descendants achieves stronger query correspondence than the node itself
\begin{equation}
    S(u,q) \geq \max_{v\in\operatorname{Desc}(u)} S(v,q)
    \label{eq:atom_condition}
\end{equation}
Intuitively, this indicates that further decomposition does not reveal a more query-relevant substructure.
The current component is therefore retained at the current scale under the query-similarity criterion.

Conversely, if $S(u,q) < \max_{v\in\operatorname{Desc}(u)} S(v,q)$, at least one finer-scale descendant provides stronger query correspondence.
\method{} therefore continues splitting $u$ and recursively applies the same criterion to its children.
This criterion induces a query-dependent semantic resolution.
A region is preserved at a coarse scale when its finer structures provide no additional query evidence, while regions containing more discriminative substructures are recursively decomposed to finer scales.

\textbf{Temporal continuity of final atoms.}
A retained hierarchy node may contain multiple temporally disconnected runs.
We finally decompose these nodes into the continuous components, with each component is treated as an individual semantic atom.
The resulting atom set is $\mathcal{A}=\{A_1,\ldots,A_M\}$, ordered chronologically along the video.
After this step, all subsequent proposal construction and evaluation operate on $\mathcal{A}$ rather than on the original fixed-length clips.

\tr{\textbf{Rationale of query-adaptive pruning.} 
Comparing query similarity between a node and its descendants enables adaptive selection of the parsing granularity. 
Overly coarse segments containing irrelevant content tend to have more query-relevant descendants, motivating further partitioning. 
In contrast, overly fine, query-irrelevant, or semantically complete segments generally lack more relevant descendants, indicating that further partitioning is unnecessary or may disrupt semantic completeness. }

\subsection{Candidate connectivity persistence}
\label{sec:candidate_persistence}
\vspace{-0.2cm}
\begin{wrapfigure}{lt}{0.6\textwidth}
    \centering
    \includegraphics[width=1\linewidth]{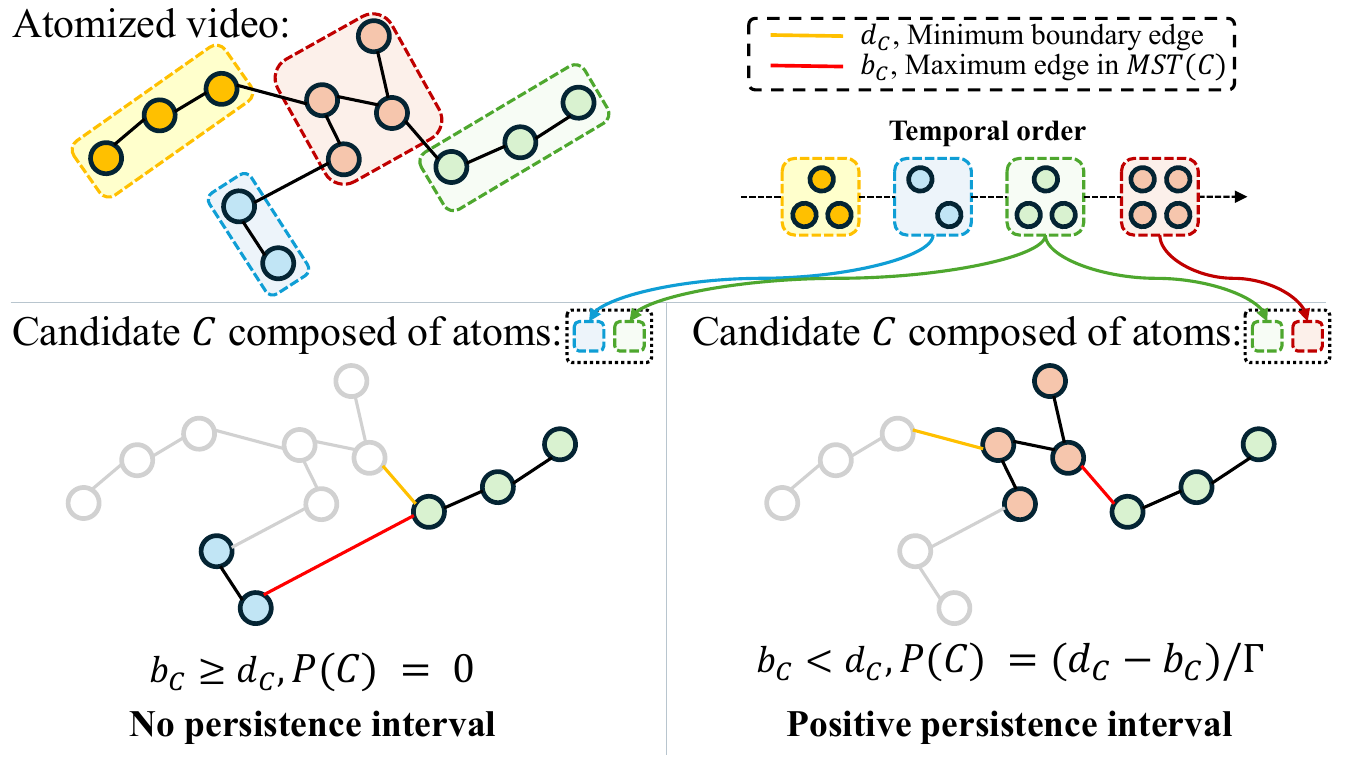}
    \setlength{\abovecaptionskip}{-0.2cm}
    \setlength{\belowcaptionskip}{-0.0cm}
    \caption{
    Candidate persistence $P(C)$. 
    %For a candidate $C$, we define its internal connectivity scale $b_C$ as the largest edge weight in $\mathrm{MST}(C)$, and its external attachment scale $d_C$ as the smallest edge connecting $C$ to the rest of the video.
    %If $b_C \ge d_C$, the candidate attaches to its surroundings before becoming internally connected and thus has no independent persistence interval; otherwise, its persistence is $P(C)=(d_C-b_C)/\Lambda$, where $\Lambda$ normalizes by the maximum edge weight of the full MST.
    }
    \label{fig:persis}
    \vspace{-0.2cm}
\end{wrapfigure}
While semantic atoms provide adaptive primitives for query alignment and subsequent candidate construction, query relevance alone is insufficient to guarantee that a candidate forms a structurally coherent region within the video.
To address this limitation, we introduce \textbf{candidate persistence}, which quantifies the structural integrity of a candidate segment.
Specifically, for a candidate $C$ covering a set of underlying base clips $\mathcal{I}_C$, candidate persistence measures how long $C$ exists as an independent connected component during the $H_0$ filtration, as illustrated in Figure~\ref{fig:persis}.

\textbf{Internal connectivity scale.}
By denoting the subgraph of $G$ induced by the clips in $\mathcal{I}_C$ as $G[\mathcal{I}_C]$, we define the internal connectivity scale $b_C$ as the largest edge weight in the minimum spanning tree of this induced subgraph
\begin{equation}
    b_C
    =
    \max_{e\in
        \operatorname{MST}(G[\mathcal{I}_C])}
    w(e).
    \label{eq:birth_candidate}
\end{equation}
Equivalently, $b_C$ is the smallest threshold at which all clips within candidate $C$ become connected.
Thus, $b_C$ characterizes the amount of structural variation that must be tolerated before the candidate forms a complete internal component.
A smaller $b_C$ indicates stronger internal compactness.

\textbf{External attachment scale.}
We next measure when candidate $C$ first connects to the remaining video.
Its external attachment scale is defined as
\begin{equation}
    d_C
    =
    \min_{\substack{
        i\in\mathcal{I}_C,\ j\notin\mathcal{I}_C
    }}
    D_{ij}.
    \label{eq:external_attachment}
\end{equation}
Equivalently, $d_C$ is the smallest filtration threshold at which any clip inside $C$ becomes connected by an edge to a clip outside $C$.
A large $d_C$ therefore indicates that the candidate is well separated from its surrounding video content.

Together, $b_C$ and $d_C$ define the structural lifetime of candidate $C$.
We define the normalized candidate persistence as
\begin{equation}
    P(C)
    =
    \frac{
        \max(0,d_C-b_C)
    }{
        \Gamma
    },
    \label{eq:candidate_persistence}
\end{equation}
where $\Gamma=\max_{e\in\mathcal{T}} w(e)$ is the largest edge weight of the minimum spanning tree of the complete video.
This candidate persistence quantifies the integrity and compactness of internal semantics from a hierarchical perspective, providing a novel and hyperparameter-free candidate connectivity estimation principle complementary to the query alignment.
A more detailed definition and property discussion of this candidate persistence $P(C)$ are provided in Appendix~\ref{app:CP}. 
We also analyze the sensitivity of $P(C)$ with respect to small perturbations of edge weights in Appendix~\ref{app:stability}.

\tr{\textbf{Rationale of candidate persistence.}
While $H_0$ filtration captures hierarchical video structures, simply combining the resulting atoms overlooks their structural relationships. 
Candidate Persistence (CP) complements semantic relevance by evaluating structural coherence, favoring candidate moments that are both semantically aligned and temporally compact and complete.}

\subsection{Atom-level candidate scoring and prediction}
\label{sec:candidate_scoring}

Given the adaptively discovered semantic atoms $\mathcal{A} = \{A_1, \ldots, A_M\}$, candidate segments are formed as temporally contiguous subsets of these atoms, yielding $M(M+1)/2$ candidates for $M$ atoms.
Note that any subsequent candidate generation and evaluation methods can be seamlessly applied to the atoms discovered by \method{} simply by replacing standard frame- or clip-level units with semantic atoms.
However, as the candidate generation strategy is not the primary focus of this paper, we evaluate \method{} using a widely adopted candidate generation and query alignment framework~\citep{SPL,TFVTG,TAG}.

For a candidate segment $C$, let $\mathcal{A}_C \subseteq \mathcal{A}$ denote the set of atoms contained in $C$, and $\overline{\mathcal{A}}_C = \mathcal{A} \setminus \mathcal{A}_C$ denote the background atoms outside $C$.
Because temporal moment localization aims to maximize query relevance within the target moment while minimizing it outside, we define the contrastive atom-level grounding score as:
\begin{equation}
    S_{\mathrm{rel}}(C)
    =
    \frac{1}{|\mathcal{A}_C|}
    \sum_{A_m \in \mathcal{A}_C} s(A_m, q)
    -
    \frac{1}{|\overline{\mathcal{A}}_C|}
    \sum_{A_m \in \overline{\mathcal{A}}_C} s(A_m, q).
    \label{eq:relative_candidate_score}
\end{equation}

We further integrate the topology-derived candidate persistence term $P(C)$ defined in Eq.~\eqref{eq:candidate_persistence} to compute the topology-aware candidate score:
\begin{equation}
    S(C)
    =
    S_{\mathrm{rel}}(C)
    +
    \gamma P(C),
    \label{eq:final_candidate_score}
\end{equation}
where $\gamma$ balances the contribution of structural persistence.
Finally, the predicted temporal moment is obtained according to the candidate score (see Appendix~\ref{app:adddetail} for further details on atomization and candidate strategy).
\vspace{-0.4cm}
\section{Experiments}
\label{sec:experiments}
\renewcommand{\arraystretch}{1.0}
\begin{table}[t]
  \setlength{\abovecaptionskip}{-0.0cm}
  \setlength{\belowcaptionskip}{-0.0cm}
\caption{Comparison results on QVHighlights. Best results are indicated in \textbf{bold}, second best results are \underline{underlined}.}
\centering\setlength{\tabcolsep}{0.5mm}%\scriptsize
\begin{tabular}{lcccccccccc}
\hline
\multirow{2.5}{*}{Method}&\multirow{2.5}{*}{Venue} & \multicolumn{4}{c}{QVHighlights test} & \multicolumn{4}{c}{QVHighlights val} \\
\cmidrule(lr){3-6}\cmidrule(lr){7-10}
&& R1,0.5 & R1,0.7 & mAP,0.5 & mAP,avg & R1,0.5 & R1,0.7 & mAP,0.5 & mAP,avg \\
\midrule
VideoLLaMa & EMNLP'23 & 17.1 & 6.7 & 18.2 & 6.2 & 18.5 & 6.9 & 17.8 & 7.1 \\
VideoChatGPT & ACL'24 & 21.1 & 10.2 & 22.8 & 9.5 & 22.4 & 10.8 & 21.9 & 10.3 \\
UniVTG & ICCV'23 & 25.2 & 9.0 & 27.4 & 10.9 & -- & -- & -- & -- \\
Moment-GPT & AAAI'25 & 58.3 & 37.7 & 55.1 & 35.0 & 58.9 & 38.6 & 55.7 & 35.9 \\
GranAlign & AAAI'26 & \underline{59.92} & 39.3 & 58.94 & 38.23 & \underline{61.94} & 41.81 & 59.63 & 39.12 \\
Self-SiMS & ECCV'26 & 59.7 & \underline{42.2} & \underline{59.2} & \underline{38.3} & 61.0 & \underline{43.2} & \underline{60.5} & \underline{39.3} \\
\midrule
\method{} & - & \textbf{62.91} & \textbf{42.47} & \textbf{59.68} & \textbf{39.76} & \textbf{63.68} & \textbf{43.87} & \textbf{60.97} & \textbf{40.06} \\
\bottomrule
\end{tabular}
\label{tab:qvhighlights}
\vspace{-0.3cm}
\end{table}

\begin{table}[t]
  \setlength{\abovecaptionskip}{-0.0cm}
  \setlength{\belowcaptionskip}{-0.0cm}
\caption{Comparison results on Charades-STA and ActivityNet-Captions. Best results are indicated in \textbf{bold}, second best results are \underline{underlined}.}
\label{tab:chac}
\centering\setlength{\tabcolsep}{1.4mm}
\begin{tabular}{llrrrrrrrr}
\toprule
\multirow{2.5}{*}{Method}&\multirow{2.5}{*}{Venue}&\multicolumn{4}{c}{Charades-STA}&\multicolumn{4}{c}{ActivityNet-Captions}\\
\cmidrule(lr){3-6}\cmidrule(lr){7-10}
&&R1,0.3&R1,0.5&R1,0.7&mIoU&R1,0.3&R1,0.5&R1,0.7&mIoU\\
\midrule
UniVTG & ICCV'23 & 44.09 & 25.22 & 10.03 & 27.12 & - & - & - & - \\
Frozen VLM & WACV'24 & 56.77 & 42.93 & 20.13 & 37.92 & 48.28 & 27.90 & 11.57 & 32.37 \\
TFVTG & ECCV'24 & 67.04 & 49.97 & 24.32 & 44.51 & 49.34 & 27.02 & 13.39 & 34.10 \\
Moment-GPT & AAAI'25 & 58.2 & 38.4 & 21.6 & 36.5 & 48.1 & 31.1 & 14.9 & 30.8 \\
GranAlign & AAAI'26 & 59.1 & 39.6 & 22.7 & 38.0 & 50.3 & \underline{34.0} & \underline{16.5} & 33.1 \\
TAG & BMVC'25 & 67.82 & 48.58 & 26.67 & 45.69 & \underline{51.88} & 28.91 & 15.07 & \underline{36.55} \\
Self-SiMS & ECCV'26 & 62.7 & 39.7 & 21.0 & 41.9 & 49.9 & 28.2 & 13.8 & 34.7 \\
RobustVTG & CVPRW'26 & 68.63 & \underline{50.27} & \textbf{28.92} & \underline{46.93} & 50.25 & 30.18 & 13.90 & 34.49 \\
T2SGrid & CVPR'26 & \underline{71.4} & 47.0 & 20.7 & 44.9 & 44.8 & 26.8 & 16.1 & 32.5 \\
\midrule
\method{} & - & \textbf{72.13} & \textbf{50.79} & \underline{27.58} & \textbf{47.18} & \textbf{53.82} & \textbf{35.66} & \textbf{16.68} & \textbf{37.74} \\
\bottomrule
\end{tabular}
\vspace{-0.2cm}
\end{table}
\vspace{-0.2cm}
\subsection{Benchmarks and evaluation}
\vspace{-0.2cm}
\textbf{Datasets and metrics.}
Charades-STA \citep{ctrl}, ActivityNet-Captions \citep{activitynet} and QVHighlights \citep{qvhighlights} are used to evaluate our proposed \method{}.
Following previous works, R1,$\tau$ is used for evaluation. 
Charades-STA and ActivityNet-Captions use $\tau\in\{0.3,0.5,0.7\}$ and mIoU, the mean rank-1 IoU. 
QVHighlights uses R1,0.5 and R1,0.7, taking the best overlap with its relevant moments per query. Standard QVHighlights mAP evaluates scored moment lists, and mAP@avg averages thresholds $0.50,0.55,\ldots,0.95$ \citep{qveval}.

\textbf{Implementation.}
We evaluate \method{} based on frozen Qwen3-VL-Embedding 2B \citep{qwenembedding}. 
Default clips use a 5-frame window and 2-frame stride, sampled at 1 fps on Charades-STA and 0.5 fps on QVHighlights and ActivityNet-Captions. 
The weight of candidate persistence $\gamma=0.5$ is fixed for all datasets.
Experiments run on one NVIDIA RTX 3090 Ti GPU. 
\vspace{-0.3cm}
\subsection{Comparison with prior work}
\vspace{-0.3cm}
We evaluate \method{} against a broad range of representative zero-shot video grounding methods, including VideoLLaMa~\citep{VideoLLaMA}, VideoChatGPT~\citep{VideoChatgpt}, UniVTG~\citep{Univtg}, Frozen VLM~\citep{frozen}, TFVTG~\citep{TFVTG}, Moment-GPT~\citep{MomentGPT}, GranAlign~\citep{GranAlign}, TAG~\citep{TAG}, Self-SiMS~\citep{selfsims}, RobustVTG~\citep{robust}, and T2SGrid~\citep{TSGrid}.
Table~\ref{tab:qvhighlights} presents the comparison on QVHighlights, while Table~\ref{tab:chac} reports the results on Charades-STA and ActivityNet-Captions.

\method{} achieves the best results on 15 out of the 16 reported metrics.
These consistent improvements across all three benchmarks strongly support our central hypothesis: grounding over query-conditioned semantic units provides a more effective representation than relying exclusively on uniformly predefined clips.

Furthermore, recent approaches are typically built upon significantly larger MLLMs/LLMs compared to our 2B \method{}—for instance, Self-SiMS uses an 11B LLaMA-3.2, GranAlign employs at least an 8B LLaMA3 alongside a Qwen2.5-VL-7B, and T2SGrid adopts a Qwen3-VL-8B.
Moreover, many of these methods rely on computationally expensive MLLM inference at test time to rewrite queries or generate video captions (e.g., Moment-GPT, GranAlign).
In contrast, \method{} solely utilizes a 2/8B Qwen3-VL-Embedding backbone to extract multimodal features, requiring no test-time MLLM inference such as captioning or query rewriting.
Although models like TAG~\citep{TAG} and RobustVTG~\citep{robust} use a smaller 1.2B BLIP-2 backbone, \method{} substantially outperforms them across Charades-STA, ActivityNet-Captions, and TACoS (detailed in Appendix~\ref{app:tacos}).
A corresponding controlled study in Table~\ref{tab:ablmain} further confirms that the superiority of \method{} is genuinely driven by query-conditioned adaptive atomization, rather than solely attributable to stronger backbone features.

\vspace{-0.4cm}
\subsection{Ablation study}
\vspace{-0.3cm}
We conduct component-wise ablations on Charades-STA to analyze the contribution of Atom Mining (AM), Contrastive Grounding Score (CGS), and Candidate Persistence (CP).
The results are reported in Table~\ref{tab:ablmain}.
To evaluate the candidate quality, we additionally report oracle performance, where the candidate with the highest IoU with the ground truth is selected.

\textbf{Effect of AM.}
The first row removes atom mining and directly enumerates candidates over the original clips using CGS for ranking.
This configuration achieves very high oracle performance \tr{through exhaustive enumeration} but substantially lower localization accuracy. 
\tr{
We further explore a lightweight boundary refinement strategy to improve localization precision and mitigate the reduction in Oracle Performance introduced by atomization, with details and experimental results provided in Appendix~\ref{app:boundary}.
}
We further restrict the $H_0$ construction to a temporal-adjacent graph, denoted as ``TG only'', where edges are included only between temporally neighboring clips.
The localization and oracle performances are slightly below the full model.
Consequently, constructing the merge hierarchy from the complete graph provides a more informative structural representation than relying exclusively on temporal adjacency.
To further verify the superiority of \method{} over clustering for video content parsing, we implemented the clustering method following TAG~\citep{TAG} and its official repository. The results show degradation in both localization accuracy and proposal quality. Compared with clustering with a fixed number of clusters, \method{} benefits from its adaptive atomization governed by the inherent topological structure of videos and query semantics.
\tr{To isolate the effect of query conditioning, we keep the complete-graph MST, backbone and candidate scoring fixed and replace the adaptive cut with two query-independent cuts. The distance cut uses $r\max D$, with $r=0.2$ performing best among $r\in\{0.1,0.2,0.3,0.4,0.5\}$. The fixed-count cut targets nine atoms, compared with 5.6 on average for query-adaptive pruning on Charades-STA. The adaptive cut gives higher top-1 and oracle recall than either control.}

\begin{table*}[t]
  \centering
  \setlength{\abovecaptionskip}{0.0cm}
  \setlength{\belowcaptionskip}{0.0cm}
  \caption{Components contribution study conducted on Charades-STA. AM: Atom Mining (TG only: Temporal-adjacent Graph only; Clustering: TAG-style video clip clustering), CGS: Contrastive Grounding Score (Clip: clip-based CGS), CP: Candidate Persistence, \tr{Fixed dist.: Pruning using fixed threshold based sorely on video $0.2 \text{max}(D)$, Fixed No.: Pruning with atom numbers at 9.}}
  \label{tab:ablmain}
  \setlength{\tabcolsep}{2.7mm}{
  \begin{tabular}{ccc cccccc}
    \toprule
    \multirow{2.5}{*}{AM} & \multirow{2.5}{*}{CGS} & \multirow{2.5}{*}{CP} &
    \multicolumn{3}{c}{Performance} &
    \multicolumn{3}{c}{Oracle Performance} \\
    \cmidrule(lr){4-6}
    \cmidrule(lr){7-9}
    & & & R1,0.5 & R1,0.7 & mIoU & R1,0.5 & R1,0.7 & mIoU  \\
    \midrule
    -  & $\checkmark$ & - & 42.56 & 17.23 & 35.37 & \textbf{99.27} & \textbf{98.29} & \textbf{96.35} \\
    $\checkmark$ & - & $\checkmark$ & 33.63 & 15.52 & 23.94 & 89.17 & 74.07 & 77.03 \\
    $\checkmark$ & $\checkmark$ & - & 48.80 & 25.02 & 47.10 & 89.17 & 74.07 & 77.03 \\
    \midrule
    $\checkmark$ & Clip & $\checkmark$ & 50.22 & 26.41 & 46.30 & 89.17 & 74.07 & 77.03 \\
    TG only & $\checkmark$ & $\checkmark$ & 50.32 & 26.50 & 46.28 & 87.62 & 73.81 & 75.60 \\
    Clustering & $\checkmark$ & $\checkmark$ & 49.24 & 26.06 & 46.42 & 82.49 & 71.91 & 74.09 \\
    \tr{Fixed dist.} & \tr{$\checkmark$} & \tr{$\checkmark$} & \tr{43.98} & \tr{22.36} & \tr{42.21} & \tr{83.53} & \tr{64.57} & \tr{71.56} \\
    \tr{Fixed No.} & \tr{$\checkmark$} & \tr{$\checkmark$} & \tr{47.11} & \tr{23.50} & \tr{46.33} & \tr{83.72} & \tr{70.11} & \tr{71.08} \\
    \midrule
    $\checkmark$ & $\checkmark$ & $\checkmark$ & \textbf{50.79} & \textbf{27.58} & \textbf{47.18} & 89.17 & 74.07 & 77.03 \\
    \bottomrule
  \end{tabular}
  }
  \vspace{-0.7cm}
\end{table*}

\textbf{Effect of atom-level CGS.}
Removing CGS while retaining AM and CP causes a substantial performance drop, since CP measures whether a candidate forms a structurally stable component in the video, but it does not directly measure whether that component matches the query.
We additionally replace atom-level CGS with a clip-based variant, where the similarity of each atom is approximated by averaging the query similarities of its constituent base clips.
This reduces all the metrics.
The result supports the motivation of \method{}: encoding the coherent semantic region jointly as an atom preserves richer temporal context.
\renewcommand{\arraystretch}{1.0}
\begin{table*}[t]
  \centering
  \setlength{\abovecaptionskip}{0.0cm}
  \setlength{\belowcaptionskip}{0.0cm}
  \caption{Ablation study on hyper-parameter $\gamma$, which controls the weight of the candidate persistence term. We report model performance and Top-1 candidate change statistics for $\gamma > 0$. Notably, some Top-1 ranking shifts leave the IoU with respect to ground truth unchanged.
  }
  \label{tab:ablation_gamma}
  \setlength{\tabcolsep}{1.8mm}{
  \begin{tabular}{c ccc ccccc}
    \toprule
    \multirow{2.5}{*}{$\gamma$} &
    \multicolumn{3}{c}{Performance} &
    \multicolumn{5}{c}{Top-1 Candidate Analysis ($\gamma>0$)} \\
    \cmidrule(lr){2-4}
    \cmidrule(lr){5-9}
    & R1,0.5 & R1,0.7 & mIoU & Changed & Improved & Worsened & Improvement & Worsening \\
    \midrule
    0     & 48.80 & 25.02& 47.10 & -- & -- & -- & -- & -- \\
    0.1   & 49.91 & 25.90 & \textbf{47.31} & 17.9\% & 8.2\% & 7.3\% & 0.148 & 0.139 \\
    0.3   & 50.22 & 26.41 & 47.30 & 33.9\% & 15.6\% & 14.6\% & 0.154 & 0.151 \\
    \textbf{0.5}   & \textbf{50.79} & \textbf{27.58} & 47.18 & 42.7\% & 19.6\% & 19.0\% & 0.163 & 0.164 \\
    0.7   & 50.16 & 27.01 & 46.76 & 48.1\% & 21.5\% & 22.1\% & 0.167 & 0.177 \\
    \bottomrule
  \end{tabular}
  }
  \vspace{-0.4cm}
\end{table*}

\textbf{Effect of candidate persistence.}
Removing CP decreases all the metrics.
Candidate persistence complements the cross-modal similarity by favoring candidates that are internally coherent and structurally separated from their surrounding video content.
Table~\ref{tab:ablation_gamma} further summarizes the ablation results of the persistence weight $\gamma$.
Overall performance first improves and then slightly declines as $\gamma$ increases, while the fraction of re-ranked Top-1 candidates grows monotonically.
Although the values for \textit{Improved} and \textit{Improvement} in Table~\ref{tab:ablation_gamma} do not substantially exceed those for \textit{Worsened} and \textit{Worsening}, candidate persistence consistently boosts overall localization performance.
For instance, even at $\gamma=0.7$, where \textit{Improved} and \textit{Improvement} fall below \textit{Worsened} and \textit{Worsening}, the overall R1 metrics still outperforms the baseline ($\gamma=0$).
This seemingly counter-intuitive result indicates that candidate persistence achieves a \textit{selective enhancement}: \tr{We find that CP tends to elevate poor predictions into acceptable ones rather than degrading accurate top-1 predictions (1.6\% of samples improve from $\text{IoU} < 0.1$ to $\text{IoU} > 0.3$, whereas only 0.6\% exhibit the reverse transition). This suggests that CP effectively eliminates candidates with poor structural consistency.}
A more detailed analysis of the CP distribution across various candidates is provided in Appendix~\ref{app:cpdistribution}.

\renewcommand{\arraystretch}{1.15}
\begin{table}[t]
\centering
% sub-table 1
\begin{minipage}[t]{0.6\linewidth} 
\centering
\caption{Performance gains on different VLMs.}
\vspace{-0.3cm}
\label{tab:VLM}
\setlength{\tabcolsep}{1.5pt} 
\begin{tabular}{lcccccc}
\toprule
\multirow{2}{*}{Method} & \multicolumn{2}{c}{InternVideo} & \multicolumn{2}{c}{Qwen3-VL 2B} & \multicolumn{2}{c}{Qwen3-VL 8B} \\
\cmidrule(lr){2-3} \cmidrule(lr){4-5} \cmidrule(lr){6-7}
 & R1,0.5 & mIoU & R1,0.5 & mIoU & R1,0.5 & mIoU \\
\midrule
CGS only  & 38.03 & 34.20 & 42.56 & 35.37 & 43.76 & 36.81 \\
\method{} & \textbf{48.89} & \textbf{45.29} & \textbf{50.79} & \textbf{47.18} & \textbf{51.39} & \textbf{47.62} \\
\bottomrule
\end{tabular}
\end{minipage}
% sub-table 2
\begin{minipage}[t]{0.39\linewidth}
\centering
\caption{Effect of window and stride.}
\vspace{-0.3cm}
\label{tab:window}
\renewcommand{\arraystretch}{1.0}
\setlength{\tabcolsep}{3.5pt}
\begin{tabular}{lrrr}
\toprule
$L$ / $\Delta$ &R1,0.5&R1,0.7&mIoU\\
\midrule
3 / 1&50.13&26.98&46.75\\
\textbf{5 / 2}& \textbf{50.79} & \textbf{27.58} & \textbf{47.18}\\
5 / 4&50.25&26.35&46.22\\
7 / 3&50.73&26.76&46.89\\
\bottomrule
\end{tabular}
\end{minipage}
\vspace{-0.5cm}
\end{table}

\begin{figure}[t]
\vspace{0.0cm}
  \centering
  \setlength{\abovecaptionskip}{0.0cm}
  \setlength{\belowcaptionskip}{-0.0cm}
  \includegraphics[width=0.99\linewidth]{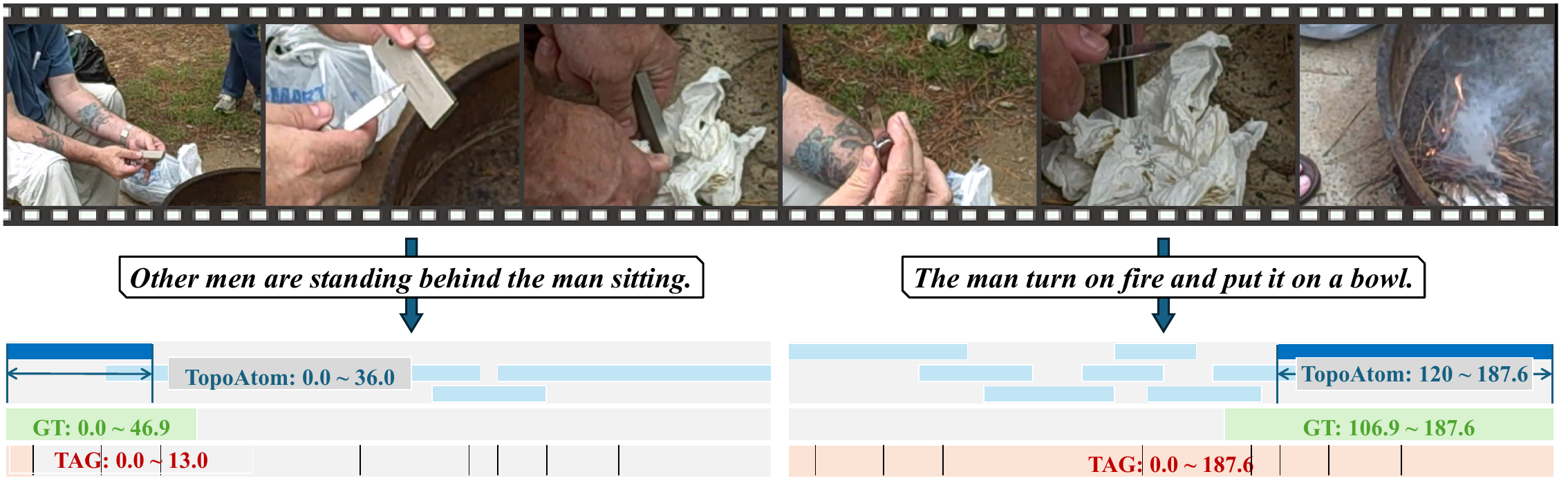}
  \caption{Qualitative visualization of query-conditioned semantic atom discovery. 
  Given different text queries for the same video, \method{} adaptively atomizes video content at flexible granularities (light blue bars: discovered semantic atoms; dark blue bars: atoms used in the final prediction). 
  In contrast, the baseline TAG applies query-agnostic segmentation with indiscriminate boundaries. 
  \method{} maintains a coarser atom for background-focused context (left) while generating finer-grained atoms to capture specific foreground actions and objects (right).
  }
  \label{fig:qualitative}
  \vspace{-0.3cm}
\end{figure}

\begin{figure}[t]
\vspace{0.0cm}
  \centering
  \setlength{\abovecaptionskip}{0.0cm}
  \setlength{\belowcaptionskip}{-0.0cm}
  \includegraphics[width=0.99\linewidth]{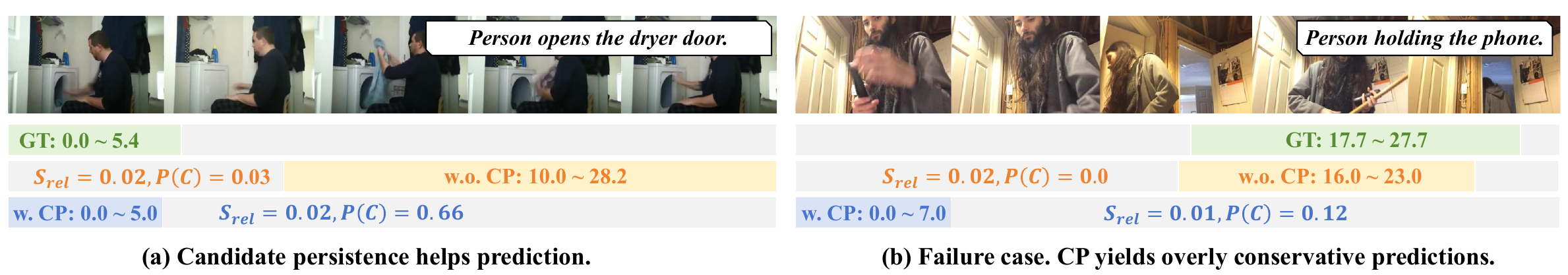}
  \caption{\tr{Qualitative analysis of candidate persistence (CP). (a) CP enables more precise and compact localization among visually similar interactions with a dryer. 
  (b) A failure case where the target moment receives a low persistence score due to the co-occurrence of the phone with other objects and abrupt visual changes, favoring a shorter segment in which the phone appears briefly.}
  }
  \label{fig:CPvis}
  \vspace{-0.5cm}
\end{figure}

\textbf{Effect of the Base Vision--Language Model.}
Table~\ref{tab:VLM} evaluates the generalization and scalability of \method{} across various frozen VLMs, including InternVideo~\citep{internvideo} and Qwen3-VL-Embedding variants.
Compared to the baseline (CGS only), \method{} consistently yields substantial performance improvements.
These persistent gains validate that our proposed semantic atomization mechanism is model-agnostic.
Furthermore, performance steadily scales up when using stronger backbones like Qwen3-VL 8B~\citep{qwenembedding}.
\method{} is specifically designed to exploit the ability of modern VLMs to jointly encode temporally continuous visual content.
For this reason, we evaluate backbones that support multi-frame or video inputs.
Using image-only VLM to compute the internal-node scores as strictly positive convex combinations of descendant leaf scores will eventually degenerate the query-adaptive pruning toward treating individual frames as atoms, details are provided in Appendix~\ref{app:vlm}.

\textbf{Hyperparameter sensitivity.}
Table~\ref{tab:window} studies the sensitivity of \method{} to the initial clip sampling strategy.
Overall, the performance remains stable across the tested configurations, indicating that \method{} is not highly sensitive to these hyperparameters.
\vspace{-0.2cm}
\subsection{Qualitative analysis}
\vspace{-0.1cm}
As illustrated in Figure~\ref{fig:qualitative}, \method{} demonstrates a clear advantage in query-conditioned adaptive granularity for video atomization. 
For a query focusing on background context (``\textit{Other men are standing behind the man sitting}''), \method{} preserves the relevant segment as a coarse semantic atom, avoiding the indiscriminate over-segmentation observed in TAG. 
Conversely, when presented with a query involving specific foreground interactions (``\textit{The man turn on fire and put it on a bowl}''), \method{} adaptively increases the temporal granularity to accurately model fine-grained events and key semantic entities (e.g., the bowl). 
These behaviors highlight the capability of \method{} to dynamically explore video semantics according to varying textual queries.
\tr{For query-irrelevant background regions, \method{} preserves nodes whose descendants exhibit no stronger query relevance, allowing background segments to remain intact even when their durations are relatively long. In contrast, for query-relevant foreground regions, even when interspersed with background content, \method{} adaptively identifies nodes containing more relevant descendants and terminates further partitioning at an appropriate granularity. By comparison, TAG relies on a fixed number of cluster centers and performs query-agnostic clustering, limiting its adaptability to diverse video structures and its ability to produce informative candidate boundaries for different queries.}
More qualitative analyses are provided in Appendix~\ref{app:vis}.

\textbf{Limitations and future directions.}
\tr{Figure~\ref{fig:CPvis} further illustrates the effects of candidate persistence (CP). 
In (a), CP effectively distinguishes the target moment from similar interactions with a dryer, yielding a more accurate and compact prediction. 
In (b), the co-occurrence of multiple objects and abrupt visual transitions reduce the persistence of the ground-truth moment, causing CP to favor a shorter segment containing a brief appearance of the phone. 
This highlights a limitation of CP when query-relevant content exhibits substantial visual variation.
Inference cost is another potential practical limitation for the extremely long videos. 
One direction for future work is to use low-cost cues to screen hierarchy nodes before encoding.}

\vspace{-0.3cm}
\section{Conclusion}
\vspace{-0.2cm}
We presented \textbf{\method{}}, a training-free framework for zero-shot video temporal grounding that replaces uniformly predefined frames or clips with query-conditioned semantic atoms. By constructing an $H_0$ merge hierarchy and performing query-adaptive top-down pruning, \method{} discovers variable-length semantic atoms that better preserve the intrinsic temporal structure of video content. 
We further introduced candidate persistence to quantify the structural stability of atom-composed moments and combine it with atom-level semantic relevance for final prediction. 
%Experiments on Charades-STA, ActivityNet-Captions, and QVHighlights consistently validate the effectiveness of the proposed design across different benchmarks and VLM backbones. 
The experimental results support a broader perspective for zero-shot video grounding: the temporal primitives used for localization should be adaptively discovered from the video structure and the query, rather than fixed in advance.

\subsection*{AI use statement}
In this work, we have not used generative AI tools for any tasks with required disclosure (e.g., generating synthetic data sets, developing theoretical models, formulating or proving mathematical claims, proposing hypotheses, designing methodology, implementing methods, or interpreting results). Additionally, we used generative AI tools for polishing parts of the manuscript to improve readability. We have reviewed all AI-assisted work. Specifically, all AI-edited text was carefully checked by the authors word-by-word to ensure that the original meaning is strictly preserved. We take responsibility for the final content of this work, including text, claims or artifacts produced with the aid of generative AI.

\bibliography{iclr2027_conference}
\bibliographystyle{iclr2027_conference}
\clearpage
\appendix

\section{Additional experimental results}

\subsection{Implementation details}\label{app:adddetail}
\textbf{Atomization.} In our experiments, considering that even local video semantics require adequate context to be expressed more accurately, we extract local video representations using overlapping clips as the foundation for video topological structure analysis.
Under this strategy, adjacent clips share sampled frames, so temporally neighboring semantic atoms also contain overlapping regions. 
Overlapping windows provide temporal context for feature extraction. 
The merge hierarchy is constructed solely from pairwise feature distances, without an additional edge term based on temporal overlap.

\textbf{Candidate generation and evaluation.}
Suppose for an atom $A_i \in \mathcal{A}=\{A_1,\ldots,A_M\}$, whose start and end timestamps are denoted as $A^s_i$ and $A^e_i$, respectively; then the start and end timestamps of a candidate composed of atoms from the $l$-th to the $r$-th are $A^s_l$ and $A^e_r$.
For all candidate segments in the candidate pool $\mathcal{C}$, we first compute their base candidate scores $S(C)$ via Eq.~\eqref{eq:final_candidate_score}. 
\tr{Given the objective of video grounding, the full video should not be returned as a prediction. Therefore, we exclude the full candidate in our implementation to avoid undefined division by zero in Eq.~\ref{eq:relative_candidate_score}.}
Following previous candidate-based temporal grounding practices~\citep{TAG_code,TFVTG_code} that evaluate query alignment by taking the contrastive difference between intra-segment and extra-segment query evidence, we perform min-max normalization on these base scores across all candidates
\begin{equation}
\bar{S}(C) = \frac{S(C) - \min_{C' \in \mathcal{C}} S(C')}{\max_{C' \in \mathcal{C}} S(C') - \min_{C' \in \mathcal{C}} S(C')}.
\end{equation}
To further enhance candidate scoring through structural overlap consensus, the final prediction score for the $i$-th candidate $C_i$ is aggregated as follows
\begin{equation}
S_{\mathrm{final}}(C_i) = \bar{S}(C_i) \sum_{C_j \in \mathcal{C} \setminus {C_i}} \mathrm{IoU}(C_i, C_j)^\eta,
\label{eq:score_aggregation}
\end{equation}
where $\mathrm{IoU}(C_i, C_j)$ denotes the temporal Intersection-over-Union between candidates $C_i$ and $C_j$, and $\eta$ is a scaling exponent controlling overlap sensitivity. 
The final temporal segment prediction is performed according to $S_{\mathrm{final}}$.
To ensure a strictly fair and consistent evaluation, we adopt this exact post-processing protocol with the identical parameter setting ($\eta = 0.6$).
\tr{The key objective of this aggregation scoring scheme is to conduct mutual voting among sparse, filtered candidates to eliminate potential noise. As a widely adopted technique in related fields for enhancing localization precision, its ablation results are presented in Table~\ref{tab:appvote}.}

\begin{table*}[h]
\newtabcolor
  \centering
  \setlength{\abovecaptionskip}{0.0cm}
  \setlength{\belowcaptionskip}{0.0cm}
  \caption{\tr{Ablation of the aggregation scoring on Charades-STA. AS: Aggregated scoring strategy.}
  }
  \label{tab:appvote}
  \setlength{\tabcolsep}{1.8mm}{
  \begin{tabular}{l rrrr}
    \toprule
    Method & R1,0.3 & R1,0.5 & R1,0.7 & mIoU \\
    \midrule
    TAG w.o. AS & 65.48 & 45.25 & 23.02 & 44.75 \\
    TAG w. AS & 67.82 & 48.58 & 26.67 & 45.69 \\
    \midrule
    \method{} w.o. AS & 70.84 & 48.80 & 25.14 & 46.53 \\
    \method{} w. AS & {72.13} & {50.79} & 27.58 & {47.18} \\
    \bottomrule
  \end{tabular}
  }
  \vspace{-0.1cm}
\end{table*}

\subsection{Performance evaluation on challenging long videos}\label{app:tacos}

\begin{table*}[h]
  \centering
  \setlength{\abovecaptionskip}{0.0cm}
  \setlength{\belowcaptionskip}{0.0cm}
  \caption{Performance on TACoS dataset.
  }
  \label{tab:apptacos}
  \setlength{\tabcolsep}{1.8mm}{
  \begin{tabular}{l rrrr}
    \toprule
    {Methods} & R1,0.3 & R1,0.5 & R1,0.7 & mIoU \\
    \midrule
    ChatVTG~\citep{chatvtg} & 8.12 & 3.74 & 1.25 & 5.54 \\
    Frozen~\citep{frozen}   & 11.20 & 5.57 & - & - \\
    TFVTG~\citep{TFVTG}  & 16.40 & 9.92 & 4.22 & 11.88 \\
    TAG~\citep{TAG}   & 17.80 & 9.57 & 4.12 & 13.13 \\
    RobustVTG~\citep{robust}   & 21.64 & 12.45 & 6.75 & 15.45 \\
    \midrule
    \method{}    & \textbf{30.48} & \textbf{15.21} & \textbf{7.09} & \textbf{21.59} \\
    \bottomrule
  \end{tabular}
  }
  \vspace{-0.1cm}
\end{table*}
We further conduct evaluations on the TACoS dataset~\citep{tacos}, where videos have longer average durations (encoded in 0.5 fps) and the target segments exhibit smaller visual differences from the background. The comparison results are presented in Table~\ref{tab:apptacos}.

\subsection{Further analysis on candidate persistence}\label{app:cpdistribution}
\begin{figure}[h]
\vspace{0.0cm}
  \centering
  \setlength{\abovecaptionskip}{0.0cm}
  \setlength{\belowcaptionskip}{-0.0cm}
  \includegraphics[width=0.9\linewidth]{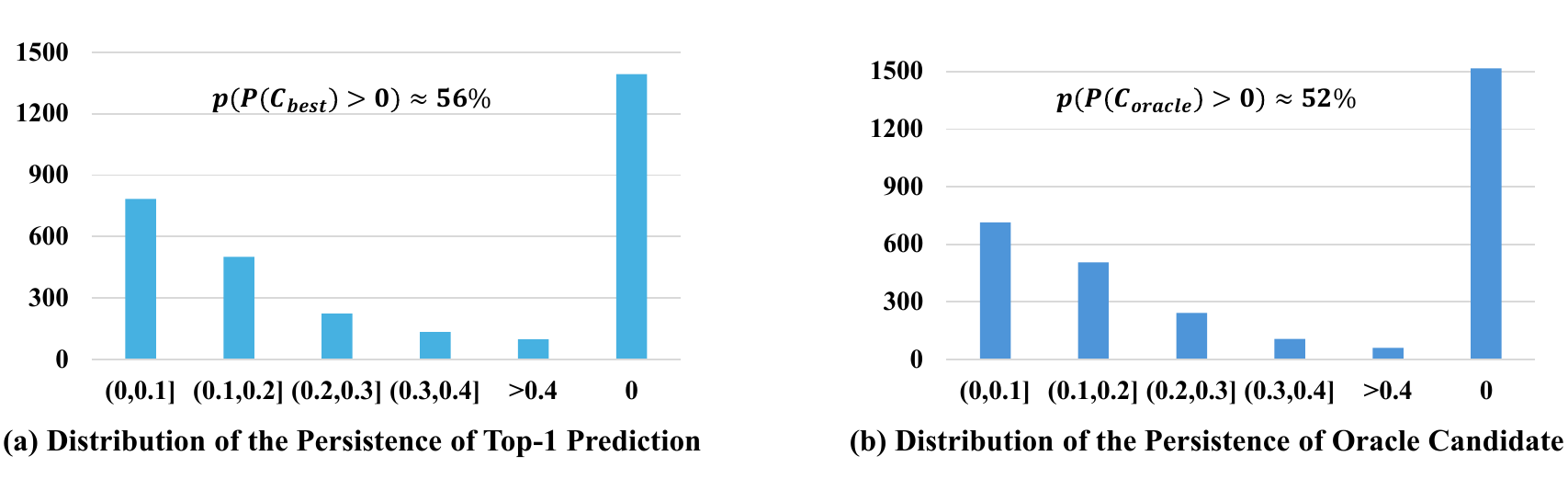}
  \caption{Distributions of the candidate persistence.
  }
  \label{fig:cph}
  \vspace{-0.1cm}
\end{figure}
To further demonstrate the candidate persistence property in \method{}, we analyze the distribution of candidate persistence for top-1 predictions and oracle candidates, as illustrated in Figure~\ref{fig:cph}.
Over half of the candidates in both categories yield candidate persistence $>0$.
This suggests candidate persistence enables extra hierarchical structure assessment beyond query-candidate semantic matching, and the two are complementary.

\tr{Table~\ref{tab:appcp} compares CP with the absolute gap $|d_C-b_C|$ on Charades-STA and ActivityNet-Captions. The absolute gap assigns a positive score even when a candidate attaches to the outside before it connects internally. CP gives such candidates zero structural bonus. The full score performs better on both datasets in this comparison. }

\begin{table}[t]
\newtabcolor
  \setlength{\abovecaptionskip}{-0.0cm}
  \setlength{\belowcaptionskip}{-0.0cm}
\caption{\tr{Additional candidate persistence with simpler structural alternatives.} }
\label{tab:appcp}
\centering\setlength{\tabcolsep}{1.4mm}
\begin{tabular}{lrrrrrr}
\toprule
\multirow{2.5}{*}{Alternatives}&\multicolumn{3}{c}{Charades-STA}&\multicolumn{3}{c}{ActivityNet-Captions}\\
\cmidrule(lr){2-4}\cmidrule(lr){5-7}
&R1,0.5&R1,0.7&mIoU&R1,0.5&R1,0.7&mIoU\\
\midrule
$-b_C$ & 44.40 & 22.13 & 41.57 & 28.15 & 12.43 & 25.38 \\
$d_C$ & 46.77 & 23.43 & 41.78 & 32.53 & 13.31 & 30.21 \\
$|d_C-b_C|$ & 48.51 & 24.45 & 44.67 & 33.92 & 15.21 & 31.95 \\
$P(C)$ w.r.t. Eq.~\eqref{eq:candidate_persistence} & 50.79 & 27.58 & 47.18 & 35.66 & 16.68 & 37.74 \\
\bottomrule
\end{tabular}
\vspace{-0.0cm}
\end{table}

\subsection{Inference efficiency}\label{app:time}
\begin{figure}[t]
\vspace{0.0cm}
  \centering
  \setlength{\abovecaptionskip}{0.0cm}
  \setlength{\belowcaptionskip}{-0.0cm}
  \includegraphics[width=0.5\linewidth]{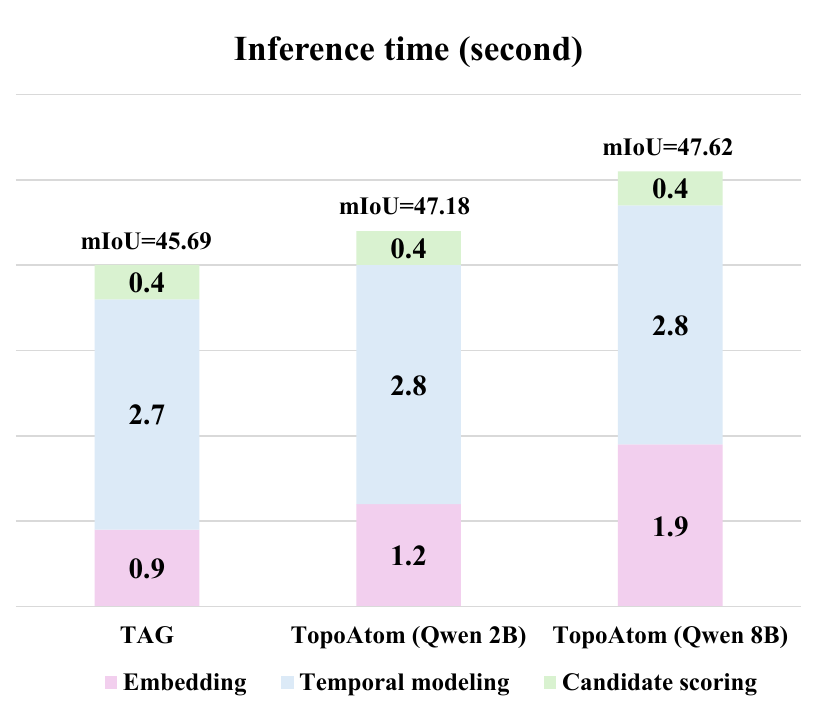}
  \caption{Runtime is decomposed into feature embedding, temporal modeling, and candidate scoring.
    TAG is faster mainly due to its substantially lower embedding cost, while the differences in temporal modeling and candidate scoring are relatively small.
    \method{} achieves higher localization accuracy at the cost of additional VLM encoding, with Qwen3-VL-8B reaching the best mIoU.
  }
  \label{fig:apptime}
  \vspace{-0.1cm}
\end{figure}

Figure~\ref{fig:apptime} compares the inference cost of TAG and \method{} under different VLM backbones on Charades-STA.
The main efficiency gap comes from the embedding stage: TAG requires only $0.9$s for feature extraction, whereas \method{} takes $1.2$s with Qwen3-VL-2B and $1.9$s with Qwen3-VL-8B due to the additional encoding of hierarchy-induced video segments.
In contrast, the cost of temporal modeling is comparable, ranging from $2.7$s for TAG to $2.8$s for \method{}, while candidate scoring remains negligible at about $0.4$s for all settings.
Thus, the extra runtime of \method{} is dominated by VLM embedding rather than the proposed topological modeling or candidate evaluation, and the additional computation is accompanied by consistent gains in localization accuracy.

\tr{Table~\ref{tab:appinfcost} reports long-video measurements with Qwen3-VL-Embedding 8B on one RTX 3090 Ti. The batch size is the number of hierarchy-induced video segments submitted together. }

\begin{table*}[t]
  \centering
  \small
  \setlength{\tabcolsep}{4pt}
  \caption{\tr{Long-video inference cost for TopoAtom with Qwen3-VL-Embedding 8B and TAG. 
  ANet indicates ActivityNet Captions.
  For \method{}, batch size and encoded inputs refer to hierarchy-induced video segments. 
  For TAG, they refer to individual frames sampled at 3 fps, and the reported atom count is the fixed number of clusters.}}
  \label{tab:appinfcost}
  \newtabcolor
  \begin{tabular}{llrrrrr}
    \toprule
    Dataset & Method & Batch & Latency (s) & Peak GPU (GB)
      & Avg. atoms & Avg. encoded inputs \\
    \midrule
    \multirow{2}{*}{ANet ($>2$ min)}
      & \method{} &   4 & 10.3 & 22.6 & 29.4 &   79.2 \\
      & TAG      & 256 &  6.6 & 14.5 &  9   & 1188.1 \\
    \midrule
    \multirow{2}{*}{TACoS}
      & \method{} &   2 & 16.9 & 22.7 & 35.9 &  135.5 \\
      & TAG      & 256 & 10.9 & 14.8 &  9   & 2032.6 \\
    \bottomrule
  \end{tabular}
\end{table*}

\tr{\subsection{Exploring boundary refinement beyond \method{}}\label{app:boundary}}
\tr{We further investigate a lightweight boundary refinement strategy based on the first-order temporal variation of clip--query similarity. Specifically, we smooth the clip--query similarity scores using a moving average with a window size of 3, and compute $I_t = s(v_t,q)-s(v_{t-1},q)$. For each of the top-3 predicted moments, we enumerate its subsegments $C_{[i,j]}$ and select the one maximizing the combination of its contrastive clip-level score and an increasing-trend score:
\begin{equation}
    S_{\mathrm{inc}}(C_{[i,j]})
    = \sum_{t=i}^{j} I_t \cdot \mathbb{I}(I_t > \tau),
\end{equation}
where $\tau=0.0005$ controls the sensitivity to increasing similarity trends.}

\begin{table}[t]
\newtabcolor
    \centering
    \caption{Effect of boundary refinement on Charades-STA.}
    \label{tab:boundary_refinement}
    \setlength{\tabcolsep}{5pt}
    \begin{tabular}{lcccc}
        \toprule
        Method & R1@0.5 & R1@0.7
        & Oracle R1@0.5 & Oracle R1@0.7 \\
        \midrule
        \method{}
        & 50.79 & 27.58 & 89.17 & 74.07 \\
        \method{} w. refinement
        & \textbf{51.04} & \textbf{27.74}
        & \textbf{90.41} & \textbf{76.22} \\
        \bottomrule
    \end{tabular}
\end{table}

\tr{As shown in Table~\ref{tab:boundary_refinement}, boundary refinement consistently improves both localization accuracy and Oracle Performance, with gains of 1.24 and 2.15 percentage points in Oracle R1@0.5 and R1@0.7, respectively. These results demonstrate that boundary refinement can effectively complement \method{}. While our primary objective is to discover query-adaptive video parsing granularity, incorporating boundary refinement into MST construction or top-down pruning offers a promising direction for further improving localization precision.}

\begin{figure}[t]
\vspace{0.0cm}
  \centering
  \setlength{\abovecaptionskip}{0.0cm}
  \setlength{\belowcaptionskip}{-0.0cm}
  \includegraphics[width=0.95\linewidth]{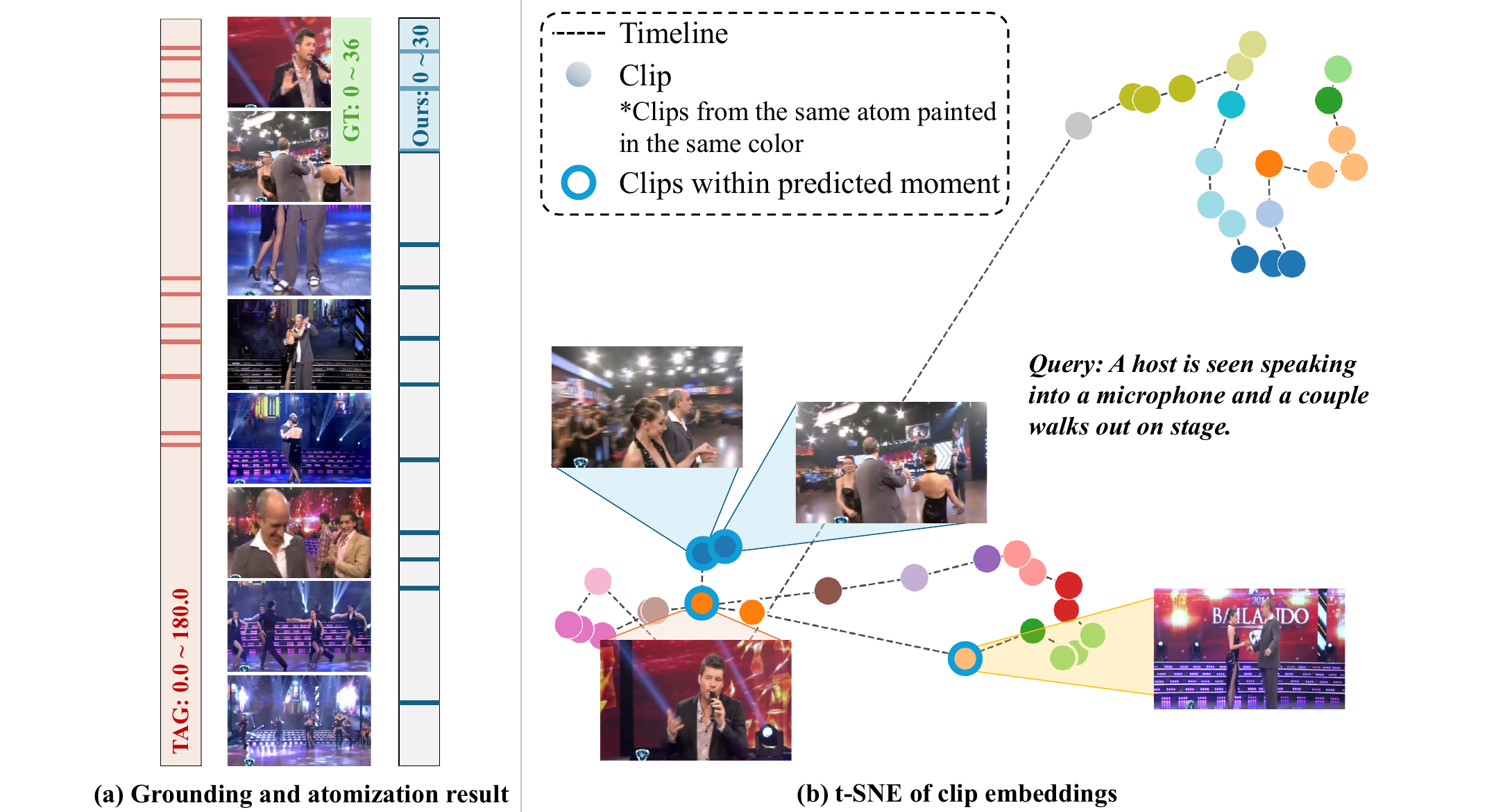}
  \caption{Qualitative visualization of query-conditioned semantic atom discovery.
  (a) Compared with TAG, \method{} produces more reasonable video splitting and a substantially more compact prediction aligned with the ground-truth moment.
  The boundaries of the TAG clusters and \method{} atoms are indicated by the lines in their bars, respectively.
  (b) A t-SNE visualization of clip features, with clips from the same discovered atom shown in the same color.
  %, illustrates how \method{} groups temporally coherent semantic content into adaptive atoms and composes them into candidate moments.
  }
  \label{fig:appvis1}
  \vspace{-0.4cm}
\end{figure}

\begin{figure}[h]
\vspace{0.0cm}
  \centering
  \setlength{\abovecaptionskip}{0.0cm}
  \setlength{\belowcaptionskip}{-0.0cm}
  \includegraphics[width=0.9\linewidth]{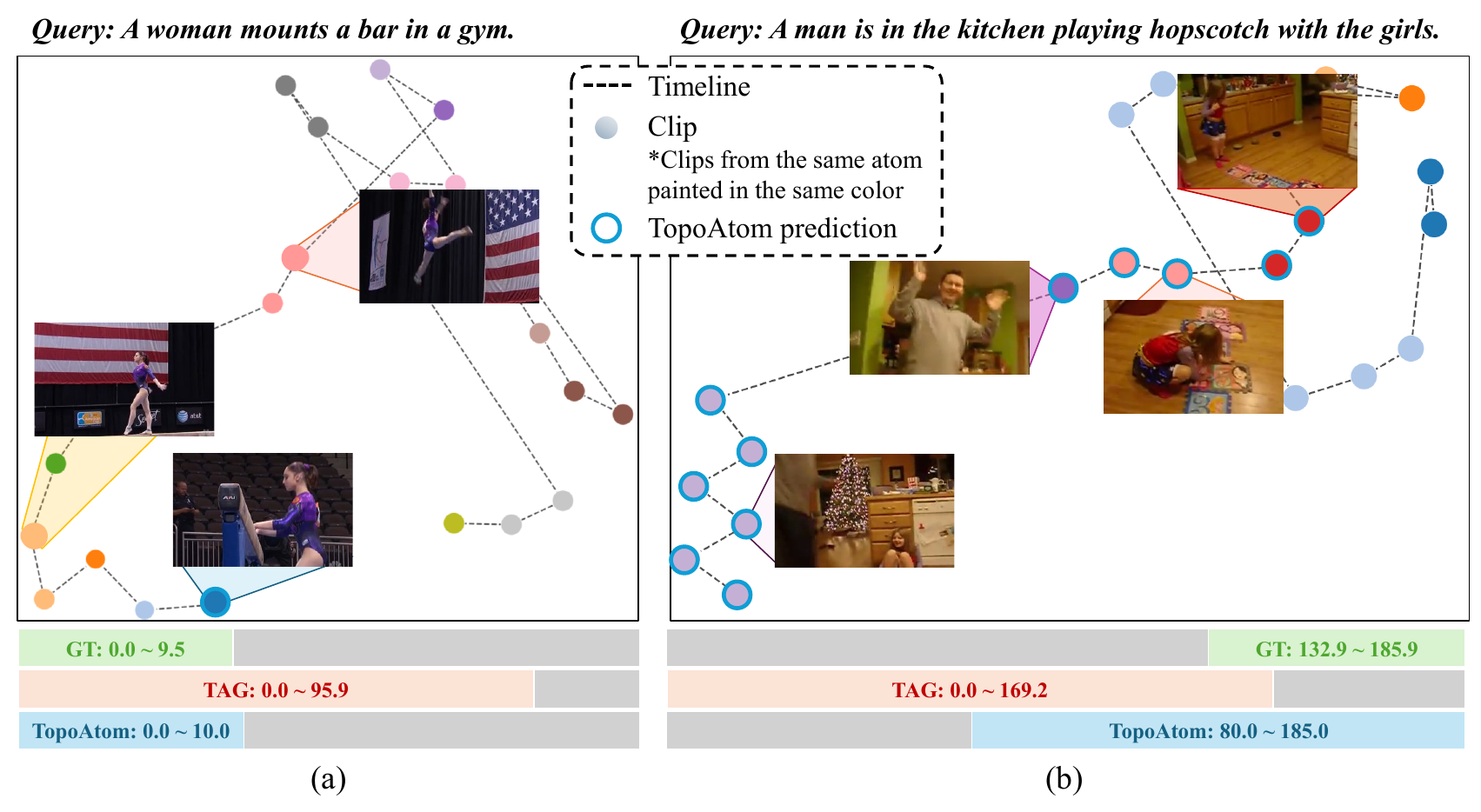}
  \caption{Clips assigned to the same semantic atom are shown in the same color, and blue outlines indicate clips covered by the \method{} prediction.
(a) \method{} accurately localizes the target moment by composing query-relevant atoms into a compact prediction.
(b) Failure case: although \method{} still produces a better prediction than TAG, the queried ``man'' appears sparsely and intermittently, even within the ground-truth interval, making it difficult to further isolate a more compact query-relevant segment.
  }
  \label{fig:appvis2}
  \vspace{-0.5cm}
\end{figure}

\subsection{Additional qualitative analysis}\label{app:vis}
Figure~\ref{fig:appvis1} provides qualitative visualization of the candidate generation and clip feature distribution.
This example illustrates how query-conditioned atom mining can suppress large irrelevant regions and construct candidate moments from locally coherent semantic content, leading to more precise temporal localization.

Figure~\ref{fig:appvis2} illustrates both a successful example and a representative failure case.
In Figure~\ref{fig:appvis2}(a), \method{} effectively groups locally coherent content into semantic atoms and predicts $0.0$--$10.0$s, closely matching the ground-truth interval of $0.0$--$9.5$s, while TAG covers the entire video.
Figure~\ref{fig:appvis2}(b) shows a more challenging case.
\method{} successfully extracts several relatively independent semantic atoms and substantially narrows the prediction compared with TAG.
However, the ``man'' specified in the query appears only intermittently throughout the relevant portion of the video and is not consistently visible even inside the ground-truth interval.
As a result, the query-conditioned evidence does not provide a sufficiently stable signal for further atom refinement, and \method{} retains a relatively broad prediction, leading to limited IoU with the ground truth.
This case highlights a limitation of the current atom-mining criterion when query-critical entities occur sparsely or discontinuously over time.

\section{Theoretical analysis}
\subsection{Candidate persistence}\label{app:CP}
Consider a complete finite graph with nonnegative symmetric weights, fixed vertices present at scale zero, and edge inclusion at $w(e)\leq\epsilon$. Let $I=\mathcal I_C$ be a nonempty proper vertex set. Define $b_C$ and $d_C$ as in the main text, including $b_C=0$ for a singleton.

\begin{theorem}[Lifetime of an exact component set]\label{thm:candidate_persistence}
For every $\epsilon\geq0$, $I$ is exactly one connected component of $G_\epsilon$ if and only if $b_C\leq\epsilon<d_C$. Hence its independent existence interval has length $(d_C-b_C)_+$.
\end{theorem}
\begin{proof}
For $|I|>1$, the induced graph is connected at threshold $\epsilon$ if and only if it contains a spanning tree with maximum edge weight at most $\epsilon$. An MST minimizes this bottleneck, so the least such threshold is $b_C$. A singleton is internally connected from zero. The set is externally isolated precisely when no crossing edge has appeared, equivalently $\epsilon<d_C$. Internal connectivity and external isolation together characterize an exact connected component.
\end{proof}

\paragraph{Relation to standard persistence.}
All ordinary $H_0$ classes are born at zero in this filtration, and finite deaths occur at component merges. A merged component does not create a new homology class. For example, if two vertices connect at weight 1 and their set connects to a third at weight 3, the set has interval $[1,3)$, but the finite barcode intervals are $[0,1)$ and $[0,3)$. Our $b_C$ is the formation scale of an exact set, not a homology-class birth. The terminology ``candidate persistence'' refers to this explicitly defined set lifetime \citep{chazal}.

\begin{corollary}[Hierarchy laminarity]\label{cor:persistence_node}
Any two vertex sets with positive exact-component lifetimes are either nested or disjoint.
\end{corollary}
\begin{proof}
Components can only merge as the threshold grows, so intersecting sets must be nested.
\end{proof}

Consequently, persistence is a selective structural bonus.

\subsection{Sensitivity of a fixed candidate}\label{app:stability}
Stability results for persistence motivate examining sensitivity to tiny perturbations \citep{cohen2007}.
\begin{proposition}[Edge perturbation bound]
For two weight matrices $W,W'$ on the same vertices with $\max_{i<j}|W_{ij}-W'_{ij}|\leq\delta$, fix a proper candidate index set $I$. Writing $p_C=(d_C-b_C)_+$, we have
\[
 |b_C-b'_C|\leq\delta,\qquad |d_C-d'_C|\leq\delta,\qquad
 |p_C-p'_C|\leq2\delta.
\]
If $\Gamma,\Gamma'\geq g_0>0$, then $|P(C)-P'(C)|\leq3\delta/g_0$.
\end{proposition}
\begin{proof}
The bottleneck representation $b_C=\min_{\tau}\max_{e\in\tau}w(e)$, over spanning trees of the induced graph, is 1-Lipschitz in the edge sup norm. The cut minimum $d_C$ is also 1-Lipschitz. The positive-part map is nonexpansive, proving the first three bounds. Applying the same bottleneck argument to the full graph gives $|\Gamma-\Gamma'|\leq\delta$. Since $p'_C\leq\Gamma'$,
\[
 \left|\frac{p_C}{\Gamma}-\frac{p'_C}{\Gamma'}\right|
 \leq\frac{|p_C-p'_C|}{\Gamma}
 +\frac{p'_C|\Gamma-\Gamma'|}{\Gamma\Gamma'}
 \leq\frac{3\delta}{g_0}.
\]
\end{proof}
Thus $d_C-b_C>2\delta$ suffices to preserve positive persistence under these perturbations.

\subsection{What scalar averaging implies}\label{app:vlm}
\begin{proposition}[Degeneracy under convex averaging of leaf scores]
Suppose every internal node is scored as a convex combination with strictly positive weights of its descendant leaf scores, and each leaf is scored by its own value. 
A non-leaf node is retained by Eq.~\eqref{eq:atom_condition} if and only if all its descendant leaf scores are equal. 
If all leaf scores are pairwise distinct, every retained node is a leaf.
\end{proposition}
\begin{proof}
A strictly positive weighted average of nonidentical values is strictly below their maximum. A maximizing leaf is a strict descendant, so such an internal node is split. 
\end{proof}

\end{document}